\documentclass{article} % For LaTeX2e
\usepackage{booktabs}
\usepackage{iclr2026_conference}
\usepackage{times}
\usepackage{graphicx}
\usepackage[colorlinks=true, urlcolor=blue]{hyperref}
\usepackage{floatrow}
\usepackage{multirow} 

\newfloatcommand{capbtabbox}{table}[][\FBwidth]

\usepackage{color}
\usepackage{soul}
\usepackage{amsmath,amsfonts,bm}

\def\eqref#1{equation~\ref{#1}}
\def\1{\bm{1}}

\DeclareMathAlphabet{\mathsfit}{\encodingdefault}{\sfdefault}{m}{sl}
\SetMathAlphabet{\mathsfit}{bold}{\encodingdefault}{\sfdefault}{bx}{n}

\title{Hojo-ASR Technical Report}

\author{HojoAI Team}
\iclrfinalcopy % Uncomment for camera-ready version, but NOT for submission.
\begin{document}

\maketitle

\begin{abstract}

% 导言区引入
% 正文中使用
Multilingual and multi-dialect speech recognition in real-world scenarios remain challenging due to complex acoustic conditions, frequent code-switching, and non-standard pronunciation. We present Hojo-ASR, a family of speech recognition models comprising Hojo-ASR-V1 for English-centric scenarios and Hojo-ASR-Multi-V1 for multilingual scenarios covering 10 foreign languages and 10 Chinese dialects. Built on the Qwen3-4B large language model, Hojo-ASR adopts a Speech-Encoder + Conformer-Adapter + LLM architecture that couples fine-grained acoustic feature extraction with long-range semantic modeling. We design a six-stage modular training pipeline and introduce Group Relative Policy Optimization (GRPO) based reinforcement learning for targeted post-training, which substantially improves robustness under noisy and conversational conditions and reduces average English word-error rate from 4.89 to 4.46. For multilingual training, we incorporate multi-objective optimization (MOO) to resolve cross-lingual gradient conflicts and mitigate performance trade-offs between languages. On the Open-ASR-Leaderboard, Hojo-ASR-V1 and Hojo-ASR-Multi-V1 achieves top-tier results for English and multilingual track respectively, outperforming strong open-source baselines such as Whisper and Qwen3-ASR-1.7B while remaining lightweight and deployment-friendly. Furthermore, we extend the model with streaming decoding, language/dialect identification, and punctuation prediction. Currently the non-streaming models have been open sourced, and the streaming models with language/dialect identification will also be released soon.

Code: \url{https://github.com/HojoAI/Hojo-ASR} 
%\href{https://github.com/hojoai/Hojo-ASR} {GitHub}

Model: \url{https://huggingface.co/HojoAI/Hojo-ASR-V1}

       \url{https://huggingface.co/HojoAI/Hojo-ASR-Multi-V1}
\end{abstract}

%% \section{Submission of conference papers to ICLR 2026}
%% 
%% ICLR requires electronic submissions, processed by
%% \url{https://openreview.net/}. See ICLR's website for more instructions.
%% 
%% If your paper is ultimately accepted, the statement {\tt
%%   {\textbackslash}iclrfinalcopy} should be inserted to adjust the
%% format to the camera ready requirements.
%% 
%% The format for the submissions is a variant of the NeurIPS format.
%% Please read carefully the instructions below, and follow them
%% faithfully.

\section{Introduction}

Automatic speech recognition (ASR) has undergone a profound transformation over the past decade. Early systems built on hidden Markov models with Gaussian-mixture or deep-neural-network acoustic models have been largely superseded by end-to-end architectures, including connectionist temporal classification (CTC) \cite{graves2006ctc}, the recurrent neural network transducer (RNN-T) \cite{graves2012transducer}, and attention-based encoder–decoder (AED) models such as Listen, Attend and Spell \cite{chan2016las}. The field took a further leap with large-scale weakly supervised pre-training: wav2vec 2.0 \cite{baevski2020wav2vec} showed that self-supervised speech representation learning yields strong acoustic encoders, while Whisper \cite{radford2022whisper} demonstrated that training on millions of hours of weakly labeled multilingual audio endows a single model with remarkable zero-shot generalization across domains and languages. These advances established the strong commercial and open-source baselines against which modern ASR systems are measured.

Nevertheless, conventional encoder-only or transducer-based models still rely principally on bottom-up acoustic pattern matching. They tend to struggle with phenomena that require higher-level linguistic understanding—long-form transcription, robustness to acoustic noise, named-entity and world-knowledge resolution, as well as the frequent code-switching, spoken-language variation, and self-correction of speech errors that are pervasive in spontaneous conversation \cite{shi2026qwen3asr}. Such limitations become especially pronounced in multilingual and multi-dialect settings, where non-standard pronunciation (e.g., erhua phonemes and polyphonic characters in Chinese) and cross-lingual mixed utterances further degrade accuracy.

A promising remedy has emerged from the large audio-language model (LALM) paradigm, in which a speech encoder is connected to a pretrained large language model (LLM) through a lightweight adapter, allowing the system to exploit the LLM's textual semantic understanding, grammatical knowledge, and reasoning capacity for transcription \cite{chu2023qwenaudio}, \cite{chu2024qwen2audio}, \cite{tang2024salmonn}. In this paradigm the model first forms a high-level understanding of the audio signal and then generates the transcription conditioned on that understanding, rather than decoding directly from acoustic features \cite{shi2026qwen3asr}. Our work follows this design: Hojo-ASR adopts the Speech-Encoder + Adapter + LLM architecture, instantiating the audio front-end with the AuT (Audio Transformer) acoustic encoder from Qwen3-Omni \cite{qwen2025qwen3omni} and the language backbone with the Qwen3-4B LLM \cite{qwen2025qwen3}. The Conformer-based adapter \cite{gulati2020conformer} projects encoder outputs into the LLM's semantic space, enabling fine-grained acoustic extraction and long-range contextual modeling within a single unified model.

Building a production-grade multilingual and multi-dialect recognizer, however, requires more than assembling an encoder–adapter–LLM pipeline. Three challenges stand out. First, modality and language alignment must be established progressively: naively training all components together leads to unstable optimization and poor acoustic–semantic coupling. Second, reinforcement-style post-training—now standard for aligning LLMs with human preferences—has few established toolchains for ASR, where the reward must be derived from transcription quality rather than human ratings. Third, multilingual fine-tuning suffers from gradient conflicts between languages: naive averaging of per-language gradients can squeeze the performance of individual languages \cite{liu2022cagrad}.

To address these, we make three methodological contributions. (i) We design a six-stage modular training pipeline that progressively unfreezes the adapter, speech encoder, and LLM decoder, first aligning acoustic representations to the LLM's semantic space and then gradually injecting dialect and multilingual capacity. (ii) We construct a reinforcement-learning post-training pipeline built on the VERL framework \cite{sheng2024verl} that samples multiple transcription hypotheses per utterance and optimizes them with Group Relative Policy Optimization (GRPO)\cite{shao2024deepseekmath} under a PPO-clip objective \cite{schulman2017ppo} regularized by a KL penalty to the supervised fine-tuned model. By comparing the relative quality of competing hypotheses rather than absolute transcription scores, GRPO yields consistent WER reductions—particularly on challenging meeting and noisy speech. (iii) For multilingual training we adopt multi-objective optimization (MOO), which resolves cross-lingual gradient conflicts at the parameter-bucket level \cite{hoang2026multilingual} using conflict-averse strategies such as CAGrad \cite{liu2022cagrad} (with PCGrad \cite{yu2020pcgrad} and MGDA\cite{sener2018mgda} as alternatives), mitigating the performance trade-offs among languages.

We present two models: Hojo-ASR-V1 for English-centric scenarios and Hojo-ASR-Multi-V1 for multilingual and multi-dialect scenarios covering 10 foreign languages and 10 Chinese dialects. On the OpenASR Leaderboard[20], Hojo-ASR-V1 attains the second rank on the English general-purpose track and Hojo-ASR-Multi-V1 reaches top-tier multilingual performance, outperforming strong open-source baselines such as Whisper \cite{radford2022whisper}, FunASR \cite{gao2023funasr}, and Qwen3-ASR-1.7B \cite{shi2026qwen3asr}, while remaining competitive with leading commercial APIs. Ablations show that GRPO reduces average English WER from 4.89 to 4.46 and MOO improves the multilingual average from 3.66 to 3.57. Beyond transcription, we extend the model with streaming decoding, language/dialect identification, and punctuation prediction, and preserve a lightweight footprint suitable for low-latency deployment.

\section{Architecture}

\subsection{overview}
\label{headings}

%% Inspired by the idea of constructing a multi-layered codebook, we 
%% propose an alternative approach by rewriting fsq values into binary. 
%% Based on the varying information content of the different bits in a 
%% binary representation, a set of multi-level token codebooks naturally %% emerges.

%% \begin{center}
%%    \url{http://www.iclr.cc/}
%% \end{center}
%% The file \verb+iclr2026_conference.pdf+ contains these
%% instructions and illustrates the
%% various formatting requirements your ICLR paper must satisfy.
%% Submissions must be made using \LaTeX{} and the style files
%% \verb+iclr2026_conference.sty+ and \verb+iclr2026_conference.bst+ (to be used with \LaTeX{}2e). The file
%% \verb+iclr2026_conference.tex+ may be used as a ``shell'' for writing your paper. All you
%% have to do is replace the author, title, abstract, and text of the paper with
%% your own.
%% 
%% The formatting instructions contained in these style files are summarized in
%% sections \ref{gen_inst}, \ref{headings}, and \ref{others} below.
  The overall model adopts the Speech Encoder + Adapter + LLM architecture, whose components are detailed as follows:
  \begin{itemize}
    \item \textbf{Speech Encoder} Built with the AuT acoustic Transformer structure from Qwen3‑Omni, it has approximately 0.6B parameters. As the core front‑end module for acoustic feature extraction, it is stacked by multiple Transformer layers.

    \item \textbf{Adapter} Implemented with the Conformer structure and around 46M parameters. This module combines the strengths of convolutional local feature modeling and attention‑based long‑range contextual modeling. It performs dimension transformation, semantic projection and cross‑modal space alignment for acoustic representations output by the speech encoder, smoothly mapping speech features into the native semantic space of the LLM.

    \item \textbf{LLM} Backboned by the Qwen3‑4B large language model with well‑balanced language modeling capability. It inherently possesses strong textual semantic understanding and grammatical error correction capacity, and adapts to transcription requirements for Chinese‑English code‑switching, Chinese dialects and multilingual inputs.
  \end{itemize}

\begin{figure}[htbp] % 使用figure环境,h是放置位置的选项,可以根据需要选择htbp等
    \centering % 居中图片
    \includegraphics[width=0.8\textwidth]{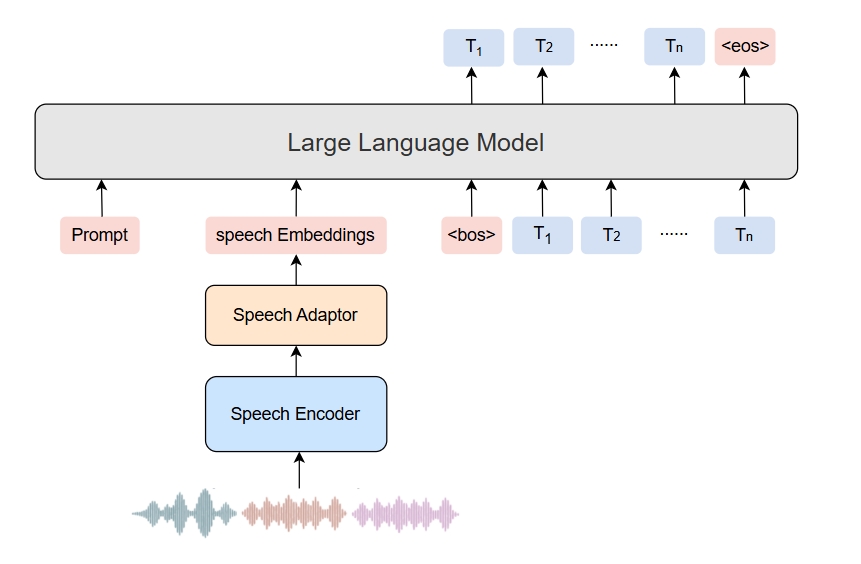}
    \caption{Architecture of our end-to-end speech recognition large model.
    The input speech waveform is first converted into a spectrogram, which is then encoded by a speech encoder.
    A lightweight speech adapter projects the encoder outputs into speech embeddings that are aligned with the large language model (LLM) token embedding space.
    These speech embeddings are concatenated with text prompts and special token (\texttt{BOS}), and fed into the LLM decoder for autoregressive text generation, producing the final transcription tokens ($T_{1}, T_{2}, \dots, \texttt{EOS}$).} % 图片标签,用于交叉引用
\end{figure}

\subsection{Data Engineering}

    For task-specific ASR training, we construct a mixed corpus of high-quality short- and long-form audio based primarily on Chinese and English datasets. This corpus improves overall transcription accuracy, increases robustness to dialectal and accented speech, and enhances recognition stability in long-context scenarios.

    Each short audio clip is limited to 30 seconds. The corpus primarily consists of Chinese and English data and is augmented with Chinese dialects and accented Mandarin. The multilingual resources cover German, French, Spanish, Portuguese, Japanese, Italian, Arabic, Korean, Russian, and other languages. We also incorporate an appropriate amount of TTS-synthesized speech to improve the model's generalization and robustness to acoustic interference.

\begin{itemize}
  \item \textbf{Acoustic pre-filtering for noise removal} Acoustic quality filtering is performed on the raw audio. Invalid or low-quality samples with low signal-to-noise ratios, severe background interference, audio corruption, or excessive proportions of silence are removed in batches to ensure a minimum level of audio quality before subsequent processing.

  \item \textbf{Cross‑validation via multi‑model ASR and quantitative fine‑filtering with WER} Multiple ASR models are used to generate independent transcriptions. Data quality is scored by calculating quantitative matching errors including WER and CER. A strict threshold of sentence‑level $\texttt{WER < 25\%}$ is adopted to eliminate low‑quality samples with severe audio‑text misalignment.

  \item \textbf{Multi‑rule secondary precise filtering} Multi‑dimensional re‑checks are applied, including consistency validation for languages and dialects, normalization compliance detection for text, and constraints on speech‑text duration ratio (text‑to‑audio duration ratio $> 10$). This further filters mis‑annotations, garbled text and samples with abnormal duration.

  \item \textbf{Targeted sampling for challenging scenarios} Real‑world audio samples matching difficult recognition cases such as long‑context speech, erhua phonemes and polyphonic characters are selectively curated to strengthen the model’s modeling capacity for special pronunciations and complex acoustic conditions.
  
  \item \textbf{Purification of mixed‑language scenarios and augmentation with synthetic data} Real‑world Chinese‑English code‑switching conversational corpora are mined and collected, covering natural mixed utterances in daily communication and professional domains. Special‑case samples for oral interpretation and disambiguation (e.g. character decomposition such as “Gong‑Chang Zhang” for surname disambiguation) are enriched. TTS‑synthesized speech supplements are added to expand scenario coverage and improve the model’s capability for spoken‑language disambiguation and mixed‑language recognition.
\end{itemize}

    \begin{figure}[htbp] % 使用figure环境,h是放置位置的选项,可以根据需要选择htbp等
    \centering % 居中图片
    \includegraphics[width=0.8\textwidth]{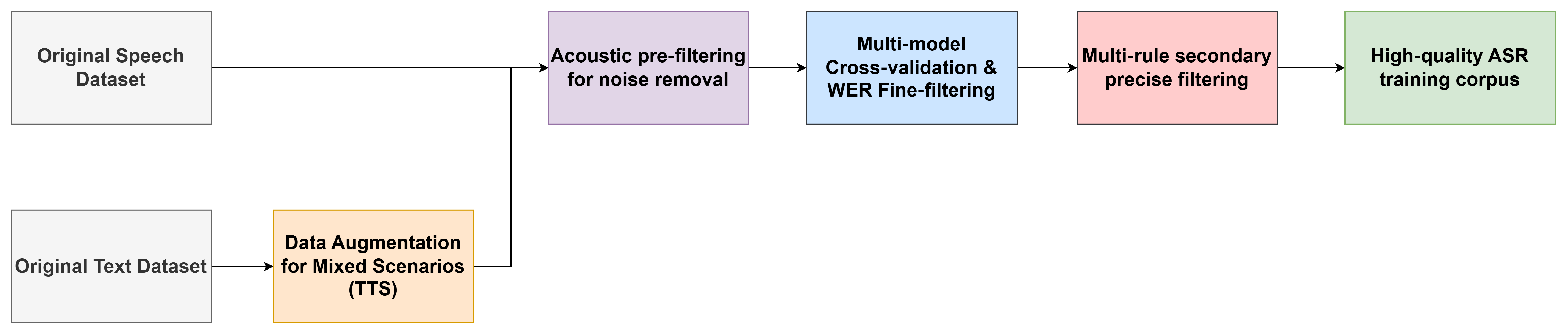}
    \caption{Pipeline for constructing a high-quality ASR training corpus. Raw speech data first undergoes acoustic pre-filtering to remove noise, while raw text data is used to synthesize speech via TTS for data augmentation in diverse scenarios. The two data streams then undergo multi-model cross-validation and WER-based fine-grained filtering, followed by precise secondary filtering based on multiple rules, to produce the final high-quality corpus.}
    % 图片标题
    \label{fig:hierachical binary token block} % 图片标签,用于交叉引用
    \end{figure}

\section{Training Strategy}
\label{training}

\subsection{supervised fine-tuning}
Training strategies for LLM-ASR have been extensively studied, and several effective ones established \cite{mu2025efficient, shao2026towards}. In our work, we also adopt a multi-stage training strategy. On the one hand, the several modules in the model framework require stepwise training to attain better performance; on the other hand, since the data scales of different languages and dialects vary drastically, adding them in stages is necessary to achieve better results on multilingual and multi-dialect speech.
\begin{itemize}
\item \textbf{Stage 1} The parameters of the speech encoder and LLM decoder are frozen, while only the Adapter module is updated. The core objective is to learn through the adapter to smoothly map and align acoustic representations output by the speech encoder into the native semantic space of the LLM, establishing basic alignment between audio-speech features and textual-linguistic features. This stage is trained on Chinese and English data at an approximate $1:1$ ratio.

\item \textbf{Stage 2} The parameters of the Adapter and LLM Decoder are frozen, and only the speech Encoder parameters are updated. With the semantic capability of the LLM kept fully stable, the core goal is to continuously strengthen the acoustic modeling for pronunciation details, intonation and prosody, speaking-rate variations, mild accents and background noise, so as to improve the purity and discriminability of speech representations. This stage is trained on Chinese and English corpora.

\item \textbf{Stage 3} The parameters of the Adapter and Speech Encoder are frozen, while the LLM Decoder is enabled for training. The core objective is to enable the large language model to fully adapt to context‑dependent expressions from speech inputs, and optimize speech‑specific text‑generation properties including colloquial sentence patterns, Chinese‑English code‑switching, word‑order logic, and prosodic sentence segmentation. This improves the fluency, semantic completeness and contextual coherence of model‑generated speech transcriptions. This stage is trained on Chinese and English corpora.

\item \textbf{Stage 4} Built upon the Chinese‑English model, Stage‑2 and Stage‑3 training procedures are repeated with dialect‑related data. The training‑data ratio is approximately \texttt{Chinese:English:dialect = 1:1:1}. Both the Encoder and LLM Decoder are trained. This step gradually compensates for differences in dialect pronunciation, accented tone variations and dialect‑specific sentence patterns, and comprehensively improves the model’s robustness for dialect recognition and accented Mandarin transcription.

\item \textbf{Stage 5} Built upon the Chinese‑English and dialect‑capable model, new speech datasets covering German, French, Spanish, Portuguese, Japanese, Italian, Arabic, Korean, and Russian are incorporated on top of the corpus used in Stage 4. This enables full‑scene coverage spanning general languages, domestic dialects and global multilingual scenarios. The layered unfreezing training procedure is adopted, where the speech encoder and LLM decoder are trained sequentially to adapt to the phonetic features and linguistic structures of individual languages. Both the speech encoder and LLM decoder are trained. This phase delivers integrated recognition across Chinese, English, multiple domestic dialects and diverse foreign languages, while balancing transcription accuracy, dialect recognition robustness, and multilingual generalization performance.

\item \textbf{Stage 6} This stage primarily conducts further data augmentation through performance evaluation across the predefined set of domains and scenarios, in order to attain wider model coverage and finer-grained refinement of model performance. First, we predefined a diverse set of topical domains spanning multiple real-world scenarios, and collected real speech data for each to build the evaluation set. Then we conducted error-attribution analysis on the  set to identify issues such as accent confusion, limited generalization to low-resource languages, acoustic interference, and unstable recognition of short utterances. We then used a multilingual speech generation model for targeted data augmentation, prioritizing error-prone topics, sentence patterns, and channel characteristics. We further supplemented the training corpus with long-tail real-world data, including complex spoken expressions and utterances in Chinese, English, and Chinese dialects of varying lengths. Using the augmented corpus, we incrementally fine-tuned the model to improve its recognition of distinctive phonetic phenomena, spoken-language variants, and semantically complex multilingual content. After multiple rounds of training and model selection, the model achieved substantially lower recognition error rates, greater stability, and stronger generalization to challenging accents, low-resource languages, and complex real-world acoustic conditions.
\end{itemize}

\subsection{Reinforcement Learning}
Reinforcement learning has been extensively applied to the further refinement of automatic speech recognition (ASR) models. In our work we build the reinforcement‑learning training pipeline based on the VERL framework.

Training Data Construction:
\begin{itemize}

\item \textbf{Motivation} Rather than evaluating the absolute quality of a single transcription, reinforcement learning for speech recognition compares multiple candidate hypotheses generated for the same utterance. The model is then updated according to the relative quality of the hypotheses within each group.

\item \textbf{Main Samples (WER: 5\%–25\%)} These utterances are generally recognizable but produce unstable transcriptions. Their candidate hypotheses exhibit clear differences in quality, yielding sufficient within-group reward variance to provide informative learning signals for gradient-based optimization.

\item \textbf{Trivial Samples (WER: 0\%)} These utterances are transcribed correctly by the model. A small proportion is included in the training data to regularize the policy, preserve the model's existing recognition accuracy, and mitigate degradation such as repetitive or garbled outputs. These samples therefore serve as a stability anchor during training.

\item \textbf{Hard Samples (WER: 25\%‑50\%)} Used as learning examples to expose the model to under‑mastered scenarios. Their proportion must be controlled to prevent low‑quality candidates from dominating gradients and inducing oscillating training updates.

\item \textbf{Ignored Samples (WER: \textgreater 50\%)} These utterances yield highly erroneous transcriptions, often because of audio--text misalignment, model hallucinations, or annotation errors. Because the resulting reward signals are unreliable and may misguide model optimization, these samples are excluded from training.
\end{itemize}

Training Methodology:

Reinforcement learning is applied on the decoder of the ASR‑LLM system. A set of transcription hypotheses are sampled (or obtained via beam search) for each audio utterance. Sentence‑level rewards are constructed based on word‑error rate (WER). GRPO is adopted to estimate relative advantages within each group, PPO‑clip is used for policy update, and KL divergence against a frozen reference model is leveraged to constrain policy drift.
\begin{itemize}
\item \textbf{GRPO} A batch of transcriptions is generated for one audio utterance. The reward for each hypothesis is computed as $r = 1 - \text{WER}$. Relative advantage A is obtained by mean‑subtraction and standard‑deviation normalization within the group. Hypotheses with $A>0$ outperform the group average and their generation probabilities are boosted; those with $A<0$ are suppressed.

\item \textbf{PPO‑clip Policy Update} After relative performance scores are acquired, the model increases token probabilities for superior transcription paths and reduces probabilities for inferior ones, while restricting each update to a small step size in the target direction.

\item \textbf{KL Regularization} The total loss consists of policy loss plus $\lambda \cdot \text{KL}$, where $\lambda=0.002$. The KL term pulls the current model close to the SFT output distribution, avoiding degradation artifacts such as repetitions, garbled tokens or broken sentence order caused by aggressive WER reduction. It enables the model to correct errors while retaining its original transcription capability.

\end{itemize}
%% Citations within the text should be based on the \texttt{natbib} package
%% and include the authors' last names and year (with the ``et~al.'' construct
%% for more than two authors). When the authors or the publication are
%% included in the sentence, the citation should not be in parenthesis using \verb|\citet{}| (as
%% in ``See \citet{Hinton06} for more information.''). Otherwise, the citation
%% should be in parenthesis using \verb|\citep{}| (as in ``Deep learning shows promise to make progress
%% towards AI~\citep{Bengio+chapter2007}.'').
%% 
%% The corresponding references are to be listed in alphabetical order of
%% authors, in the \textsc{References} section. As to the format of the
%% references themselves, any style is acceptable as long as it is used
%% consistently.

\subsection{Multi-Objective training}
\iffalse
BK‑MOO (Bucket‑Level Multi‑Objective Optimization) formulates multilingual fine‑tuning as a multi‑objective optimization problem, where each language corresponds to one objective. Instead of naively averaging gradients across languages during training, gradient conflicts among languages are resolved at the parameter bucket level, such that parameter updates avoid sacrificing performance for any individual language as much as possible.
\fi

Multi-objective optimization has attracted considerable research attention, primarily in multilingual and multi-task learning for large models. Multilingual and multi-task learning theoretically offers the advantages of parameter efficiency and positive transfer, yet in practice it is often plagued by negative interference: optimizing one objective (a particular language or task) degrades another. From an optimization perspective, such interference stems from gradient conflicts—at the shared parameters, the gradient update directions of different languages or tasks are mutually opposed (their inner product or cosine similarity is negative). Naively formulating the problem as a weighted sum of multiple losses is only reasonable when the objectives do not conflict; once competition arises, scalar weighting collapses a true trade-off frontier into a single arbitrarily chosen point.

A more rigorous approach is to formulate multilingual and multi-task learning as a multi-objective optimization (MOO) problem, whose goal is to find a Pareto-optimal solution—that is, a solution in which no objective can be improved without worsening at least one other. A recent representative work is Bucket-Level MOO \cite{hoang2026multilingual}, which frames multilingual fine-tuning as multi-objective optimization with one objective per language. Rather than simply averaging the language gradients during training, it resolves inter-language gradient conflicts at the level of parameter buckets, so that the updates avoid sacrificing any single language as much as possible.
\begin{itemize}

\item \textbf{Multilingual Sub‑objectives} Each language and dialect is treated as an independent optimization objective, rather than being aggregated with the others under a single averaged loss.

\item \textbf{Task‑Parallel Training} Each GPU is assigned to one fixed language and consumes only data of that language. Forward and backward passes produce gradients exclusively for the assigned language, ensuring language‑disentangled update signals at every training step.

\item \textbf{Disable Conventional Gradient Summation} The default direct gradient summation of DDP is disabled prior to parameter update, preventing conflicting gradient signals from being smoothed out by averaging.

\item \textbf{Conflict Resolution (CAGrad by default)} Gradient conflicts between different languages are first estimated. When conflicts exist, updates do not follow the naive averaged‑gradient direction. Instead, within the trust region around the averaged gradient, a shared update direction that prioritizes the most disadvantaged language is solved to synthesize a unified gradient.

\item \textbf{Alternative Conflict Resolution Strategies} PCGrad (projecting away conflicting gradient components) or MGDA (searching for a stable common descent direction over convex combinations of per‑language gradients) can also be adopted as alternatives.

\end{itemize}

\section{Evaluation}
To verify the comprehensice speech recognition capabilities of Hojo-ASR-V1 and Hojo-ASR-Multi-V1, we conduct standardized evaluations on the English and Multilingual speech recognition tracks of the open-asr-leaderboard. Baseline comparisons are established against mainstream closed-source commercial APIs and representative open-source speech recognition models. The compared baselines include modulate vfast, microsoft azure-speech-06-2026, elevenlabs scribe-v2, zoom scribe-v1, Qwen3-ASR-1.7B, among others, covering both commercial systems and open-source competitors to enable all-round capability benchmarking under real-world conditions. Only partial leaderboard results are presented below. The full leaderboard is available at \cite{openasr2024leaderboard}. Comparative experiments are carried out for the post-training phase to separately validate the practical performance gains brought by reinforcement learning and multi-objective optimization training.

\subsection{English (open-asr-leaderboard)}
  
    Hojo‑ASR‑v1 achieves the second‑place rank on the English general‑purpose speech recognition track of the OpenASR Leaderboard. The model delivers balanced performance across diverse mainstream English evaluation subsets, with overall WER accuracy placing it in the industry’s top‑tier. It substantially outperforms well‑established open‑source ASR baselines including Whisper and FunASR, and its English recognition capability is on par with leading closed‑source commercial speech‑recognition APIs.

  \begin{table}[htbp]
  \centering
  \caption{Word Error Rate (WER) comparison across ASR models and benchmarks.}
  \label{tab:wer-comparison}
  \resizebox{1.0\textwidth}{!}{
  \begin{tabular}{lcccccc}
    \toprule
    \textbf{Dataset} & \textbf{modulate/vfast} & \textbf{microsoft azure-} & \textbf{elevenlabs/} & \textbf{zoom/scribe} & \textbf{Qwen/Qwen3-} & \textbf{Hojo-ASR-} \\
                     &                         & \textbf{speech-06-2026}  & \textbf{scribe-v2}  & \textbf{-v1}         & \textbf{ASR-1.7B}   & \textbf{v1}      \\
    \midrule
    AMI-Cleaned          & 6.72 & 6.95 & 8.20 & 6.94 & 8.31 & 7.53 \\
    Earnings22           & 8.09 & 7.52 & 8.90 & 9.17 & 9.88 & 8.15 \\
    Gigaspeech-Cleaned   & 7.25 & 7.26 & 7.64 & 7.87 & 7.22 & 6.14 \\
    LibriSpeech-Clean    & 0.92 & 1.19 & 1.05 & 1.12 & 1.24 & 1.30 \\
    LibriSpeech-Other    & 1.88 & 2.49 & 2.32 & 2.08 & 2.92 & 3.24 \\
    SPGISpeech           & 2.41 & 2.31 & 3.01 & 1.43 & 2.58 & 1.74 \\
    Voxpopuli-AA-Cleaned & 3.74 & 3.87 & 1.41 & 3.95 & 3.01 & 3.11 \\
    \midrule
    \textbf{Average WER} & \textbf{4.43} & \textbf{4.51} & \textbf{4.65} & \textbf{4.65} & \textbf{5.02} & \textbf{4.46} \\
    \bottomrule
  \end{tabular}
  }
\end{table}

\subsection{Multilingual (open-asr-leaderboard)}

  Hojo‑ASR‑Multi‑V1 ranks sixth on the multilingual overall track of the OpenASR Leaderboard. The model exhibits balanced performance across more than ten evaluation subsets covering German, French, Spanish, Portuguese, Italian and other languages, and achieves low WER under general, noisy and conversational‑speech conditions. Its overall recognition accuracy and robustness place it among the top‑tier open‑source multilingual ASR models, with prominent cross‑lingual generalization capability compared against baselines such as Whisper and FunASR.

\begin{table}[htbp]
  \centering
  \caption{Multilingual ASR performance comparison across languages and models.}
  \label{tab:multilingual-wer}
  \resizebox{1.0\textwidth}{!}{
  \begin{tabular}{lcccccc}
    \toprule
    \textbf{Language} & \textbf{microsoft azure-} & \textbf{elevenlabs/} & \textbf{reson8/} & \textbf{modulate/} & \textbf{Qwen/Qwen3-} & \textbf{Hojo-ASR-} \\
                      & \textbf{speech-06-2026}  & \textbf{scribe-v2}  & \textbf{resonant-1} & \textbf{multilingual} & \textbf{ASR-1.7B-hf} & \textbf{Multi-V1} \\
    \midrule
    German Avg      & 1.90 & 2.24 & 2.78 & 3.44 & 3.97 & 3.97 \\
    French Avg      & 3.27 & 3.29 & 4.11 & 4.14 & 5.68 & 3.60 \\
    Italian Avg     & 2.51 & 2.49 & 2.96 & 3.16 & 5.44 & 3.40 \\
    Spanish Avg     & 2.25 & 2.32 & 2.66 & 2.98 & 3.80 & 3.16 \\
    Portuguese Avg  & 3.10 & 2.90 & 3.50 & 4.90 & 6.31 & 3.95 \\
    \midrule
    \textbf{Language Averages} & \textbf{2.61} & \textbf{2.65} & \textbf{3.20} & \textbf{3.72} & \textbf{5.04} & \textbf{3.56} \\
    \bottomrule
  \end{tabular}
  }
\end{table}

\subsection{Reinforcement Learning}

  Based on the table above, we compare the Word Error Rate (WER) results between the SFT baseline model and the RL model integrated with GRPO reinforcement learning across multiple English test sets. It can be observed that reinforcement learning yields WER reductions on all test subsets, with the average WER dropping from 4.89 to 4.46. The performance gains from reinforcement‑learning optimization are more pronounced for challenging scenarios such as meeting speech (AMI) and noisy speech (LibriSpeech‑Other). This validates that post‑training reinforcement learning effectively improves transcription accuracy and enhances the generalization capability of the model for real‑world complex conditions.

  \begin{table}[htbp]
  \centering
  \caption{Comparison of SFT and RL models across ASR benchmarks.}
  \label{tab:sft-rl-comparison}
  \resizebox{1.0\textwidth}{!}{
  \begin{tabular}{lcccccccc}
    \toprule
    \textbf{Model} & \textbf{AMI} & \textbf{Earnings22} & \textbf{Gigaspeech} & \textbf{LibriSpeech-Clean} & \textbf{LibriSpeech-Other} & \textbf{SPGISpeech} & \textbf{Voxpopuli} & \textbf{Average} \\
                   &              &                     &                     & \textbf{-Clean}      & \textbf{-Other}      &                   &                   & \textbf{WER}     \\
    \midrule
    SFT Model & 8.51 & 8.47 & 6.68 & 1.68 & 3.63 & 1.91 & 3.27 & 4.89 \\
    RL Model  & 7.53 & 8.15 & 6.14 & 1.30 & 3.24 & 1.74 & 3.11 & 4.46 \\
    \bottomrule
  \end{tabular}
  }
\end{table}
\subsection{Multi-Object Optimization}

    The table below compares the average WER performance of the SFT baseline model and the model incorporated with MOO (Multi‑Objective Optimization) across five European languages: German, French, Italian, Spanish and Portuguese. It can be observed that MOO reduces the overall multilingual average WER from 3.66 to 3.57. Recognition performance is improved for German, Italian, Spanish and Portuguese, except for French, which exhibits a slight performance drop, reflecting the performance trade‑offs among different languages in multi‑objective optimization. Overall, the multi‑objective post‑training strategy achieves balanced overall optimization of multilingual recognition capability while preserving performance for individual languages as much as possible, and mitigates the performance squeezing problem in multilingual scenarios.
\begin{table}[htbp]
  \centering
  \caption{Comparison of SFT and MOO models across multilingual averages.}
  \label{tab:sft-moo-comparison}
  \resizebox{0.8\textwidth}{!}{
  \begin{tabular}{lcccccc}
    \toprule
    \textbf{Model} & \textbf{German Avg} & \textbf{French Avg} & \textbf{Italian Avg} & \textbf{Spanish Avg} & \textbf{Portuguese} & \textbf{Total} \\
                   &                     &                     &                      &                      & \textbf{Avg}        & \textbf{Averages} \\
    \midrule
    SFT Model & 4.07 & 3.65 & 3.43 & 3.18 & 3.97 & 3.66 \\
    MOO Model & 3.96 & 3.60 & 3.36 & 3.08 & 3.84 & 3.57 \\
    \bottomrule
  \end{tabular}
  }
\end{table}

\section{Capability Extension}
On the basis of fundamental speech recognition capabilities, the proposed ASR model is further equipped with extended functional modules to adapt to complex real-world application scenarios. Specifically, three key capabilities are integrated into the model framework, including streaming modeling, language and dialect identification, and punctuation prediction. 

\subsection{Streaming Modeling}

\begin{figure}[htbp]
  \centering
  \includegraphics[width=0.8\textwidth]{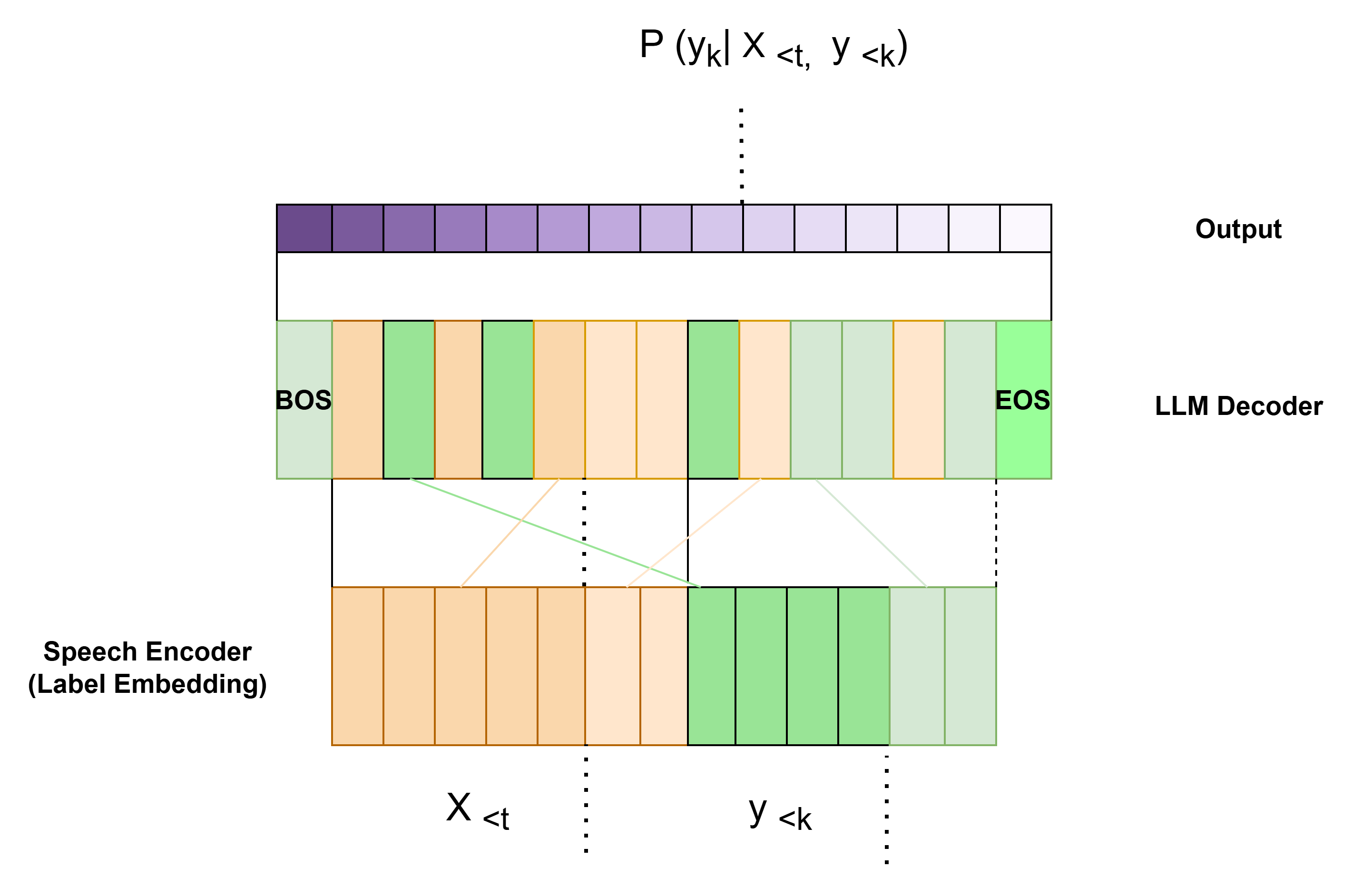}
  \caption{Overview of the streaming decoding process.}
  \label{fig:streaming-decoding}
\end{figure}

\begin{itemize}

\item Speech embeddings and text embeddings are interleaved and concatenated in a streaming processing fashion as prompts fed into the LLM. Specifically, the LLM decodes and outputs the text corresponding to the current speech chunk at each step. Upon arrival of the next speech chunk, the text embedding decoded from the previous chunk and the speech embedding derived from the current chunk are further appended to the prompt used in the preceding decoding step, and fed jointly into the LLM for subsequent decoding.

\item CTC force‑alignment is utilized to generate alignment information between speech chunks and text chunks when constructing labels for training data

\item The streaming model is initialized from the whole-utterance model and uses a chunk size of 320ms, with left context of 5 chunks.

\end{itemize}

\subsection{Language And Dialect Identification}
    Based on the Qwen3 Omni Audio encoder, we attempt to attach a language classification head after different hidden‑layer positions. Average pooling is applied to utterance‑level features before performing language classification. Experimental results show that the \textbf{$25‑th$} hidden layer yields the best performance.

\begin{table}[htbp]
  \centering
  \caption{Accuracy (ACC) across languages at different latency thresholds.}
  \label{tab:acc-latency}
  \resizebox{0.7\textwidth}{!}{
  \begin{tabular}{lcccccc}
    \toprule
    \textbf{ACC} & \textbf{Chinese} & \textbf{English} & \textbf{Cantonese} & \textbf{Japanese} & \textbf{French} & \textbf{Spanish} \\
    \midrule
    1.0s & 98.5\% & 89.2\% & 99.4\% & 89.1\% & 90.7\% & 91.2\% \\
    1.5s & 99.7\% & 96.6\% & 100\%  & 93.8\% & 97.5\% & 98.6\% \\
    2.0s & 99.9\% & 98.1\% & 99.9\% & 93.8\% & 99.3\% & 99.6\% \\
    2.5s & 100\%  & 99.2\% & 100\%  & 94.3\% & 99.5\% & 99.9\% \\
    \bottomrule
  \end{tabular}
  }
\end{table}

\subsection{Punctuation Prediction}
    LLMs possess strong contextual understanding capabilities and can infer punctuation based on semantic logic rather than merely acoustic pauses. Nevertheless, obtaining large‑scale high‑quality punctuation‑annotated ASR training data is generally challenging in multilingual scenarios. Coupling punctuation prediction with the ASR task and letting the LLM generate both outputs jointly increases the difficulty of dataset construction. Furthermore, punctuation prediction inevitably introduces certain side‑effects on ASR training. Notably, the punctuation task can achieve satisfactory performance with relatively limited training samples. Accordingly, we train a standalone punctuation module on top of the pre‑trained ASR model. This design decouples the punctuation task from the core ASR task while fully leveraging the LLM’s deep semantic comprehension, enabling dedicated optimization for improved punctuation performance.

    Specifically, a punctuation classification head is attached to the last hidden layer of the LLM. During training, ASR parameters are kept frozen. Given input speech, the LLM outputs corresponding text tokens. Each token is fed into the punctuation classification head to produce punctuation predictions. For instance, suppose the ASR model outputs three tokens: "You", "good", "<eos>". The corresponding ground‑truth labels for the punctuation head would be “<blank> <blank> !”. Each punctuation label denotes the punctuation to be inserted to the left of the corresponding ASR output token. Most tokens are assigned the <blank> label, signifying no punctuation insertion, while the <eos> token carries sentence‑ending punctuation. This approach supports punctuation insertion at sentence beginnings and endings, as well as multiple punctuation marks at a single position.
    \begin{figure}[htbp] % 使用figure环境,h是放置位置的选项,可以根据需要选择htbp等
    \centering % 居中图片
    \includegraphics[width=0.8\textwidth]{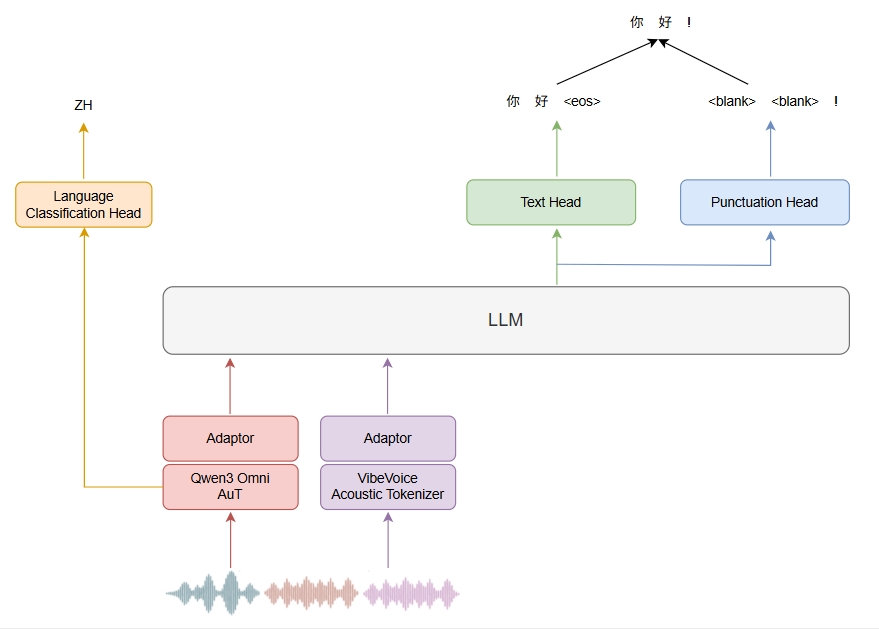}
    \caption{Architecture of the proposed LLM based speech recognition model. The LLM produces three outputs: language classification(e.g.,ZH), text tokens, and punctuation tokens.} 
% 图片标题
    \label{fig:hierachical binary token block} % 图片标签,用于交叉引用
\end{figure}
\section{Conclusion}
In this report we presented Hojo-ASR, a family of speech recognition large models designed for real-world multilingual and multi-dialect scenarios.
Centered on the Speech-Encoder + Conformer-Adapter + LLM architecture---instantiated with the AuT acoustic encoder from Qwen3-Omni and the Qwen3-4B language backbone---Hojo-ASR couples fine-grained acoustic feature extraction with the strong semantic and grammatical reasoning of a large language model.
Two variants target distinct deployment needs: Hojo-ASR-V1 for English-centric transcription and Hojo-ASR-Multi-V1 for scenarios spanning 10 foreign languages and 10 Chinese dialects.

We showed that robust recognition under complex acoustic and linguistic conditions is achieved principally through careful training design rather than scale alone.
Our six-stage modular pipeline progressively aligns the acoustic encoder, adapter, and LLM decoder, establishing stable acoustic--semantic coupling before injecting dialect and multilingual capacity.
Post-training with Group Relative Policy Optimization (GRPO) reinforcement learning yields consistent WER reductions by comparing the relative quality of competing transcription hypotheses, with the largest gains on meeting and noisy speech.
For multilingual fine-tuning, bucket-level multi-objective optimization (BK-MOO) resolves cross-lingual gradient conflicts at the parameter-bucket level, mitigating the performance trade-offs that naive gradient averaging would otherwise impose on individual languages.

Empirically, Hojo-ASR-V1 attains the second rank on the English track of the OpenASR Leaderboard (average WER~4.46), outperforming established open-source baselines such as Whisper and FunASR and remaining competitive with leading commercial APIs, while Hojo-ASR-Multi-V1 reaches top-tier open-source multilingual performance (average WER~3.56).
Ablation studies confirm the individual value of each component: GRPO lowers average English WER from 4.89 to 4.46, and BK-MOO improves the multilingual average from 3.66 to 3.57.
Beyond transcription, streaming decoding, language/dialect identification, and punctuation prediction extend the model toward practical, low-latency deployment while preserving a lightweight footprint.

\section{Contributors}
\label{sec:contributors}
We gratefully acknowledge all contributors for their dedicated efforts. The following lists recognize  all participants.

\begin{itemize}
\item \textbf{Project Sponsors:} Hengyi Zhao
\item \textbf{Contributors:} Weiyu Zhang, Jie Chen, Dan Su
\end{itemize}

\bibliography{iclr2026_conference}
\bibliographystyle{iclr2026_conference}

\iffalse
\appendix
\section{Appendix}
You may include other additional sections here.
\fi

\end{document}